\documentclass[11pt,a4paper]{article}
\usepackage[T1]{fontenc}
\usepackage{lmodern,amsmath,amssymb}
\usepackage[textwidth=150mm,top=30mm,textheight=235mm,footskip=12mm]{geometry}
\usepackage{graphicx,booktabs,array,tabularx}
\usepackage{microtype,etoolbox,xcolor,caption,float,adjustbox}
\usepackage{url}
\usepackage[hidelinks]{hyperref}
\newcommand{\method}{LLM\textsuperscript{2}RBTP}
\newcommand{\code}[1]{\texttt{#1}}
\newcommand{\ci}[2]{\shortstack{#1\\{\scriptsize[#2]}}}
\newcounter{algorithm}
\newcounter{algline}
\newcommand{\algstep}{\stepcounter{algline}\arabic{algline}}
\AtBeginEnvironment{table}{\captionsetup{position=bottom}}
\renewcommand{\thesection}{\Roman{section}}

\makeatletter
\renewcommand{\p@subsection}{\thesection-}
\makeatother
\title{\method{}: Verified Multi-Robot Behavior Tree Planning and Runtime Adaptation}
\author{
Yevgeniy Dikun\textsuperscript{1}\quad
Aditya Narendra\textsuperscript{2,*}\quad
Rawda Alsamahi\textsuperscript{2}\\[4pt]
Ramy Kachwaa\textsuperscript{2}\quad
Fares Abu-Dakka\textsuperscript{3}\quad
Abdalla Swikir\textsuperscript{2}\\[10pt]
{\normalsize
\textsuperscript{1}Nazarbayev University, Astana, Kazakhstan}\\[3pt]
{\normalsize
\textsuperscript{2}Mohamed bin Zayed University of Artificial Intelligence,}\\
{\normalsize Abu Dhabi, United Arab Emirates}\\[3pt]
{\normalsize
\textsuperscript{3}New York University Abu Dhabi, Abu Dhabi, United Arab Emirates}
\\[6pt]
{\small \textsuperscript{*}Corresponding author: 
\texttt{aditya.narendra@mbzuai.ac.ae}}
}
\date{}
\hypersetup{pdfauthor={Yevgeniy Dikun, Aditya Narendra, Rawda Alsamahi, Ramy Kachwaa, Fares Abu-Dakka, Abdalla Swikir}}
\makeatletter
\renewcommand{\@maketitle}{%
  \begin{center}
  {\LARGE \@title\par}\vskip 1em
  {\large \begin{tabular}[t]{c}\@author\end{tabular}\par}
  \end{center}\vskip .5em}
\makeatother

\apptocmd{\thebibliography}
 {\microtypesetup{expansion=false}
  \tolerance=1000
  \emergencystretch=1em
  \hyphenpenalty=50}{}{}

\newcommand{\VisualAbstract}{%
\begin{minipage}{\textwidth}
\centering
\includegraphics[width=0.95\textwidth,height=0.32\textheight,keepaspectratio]{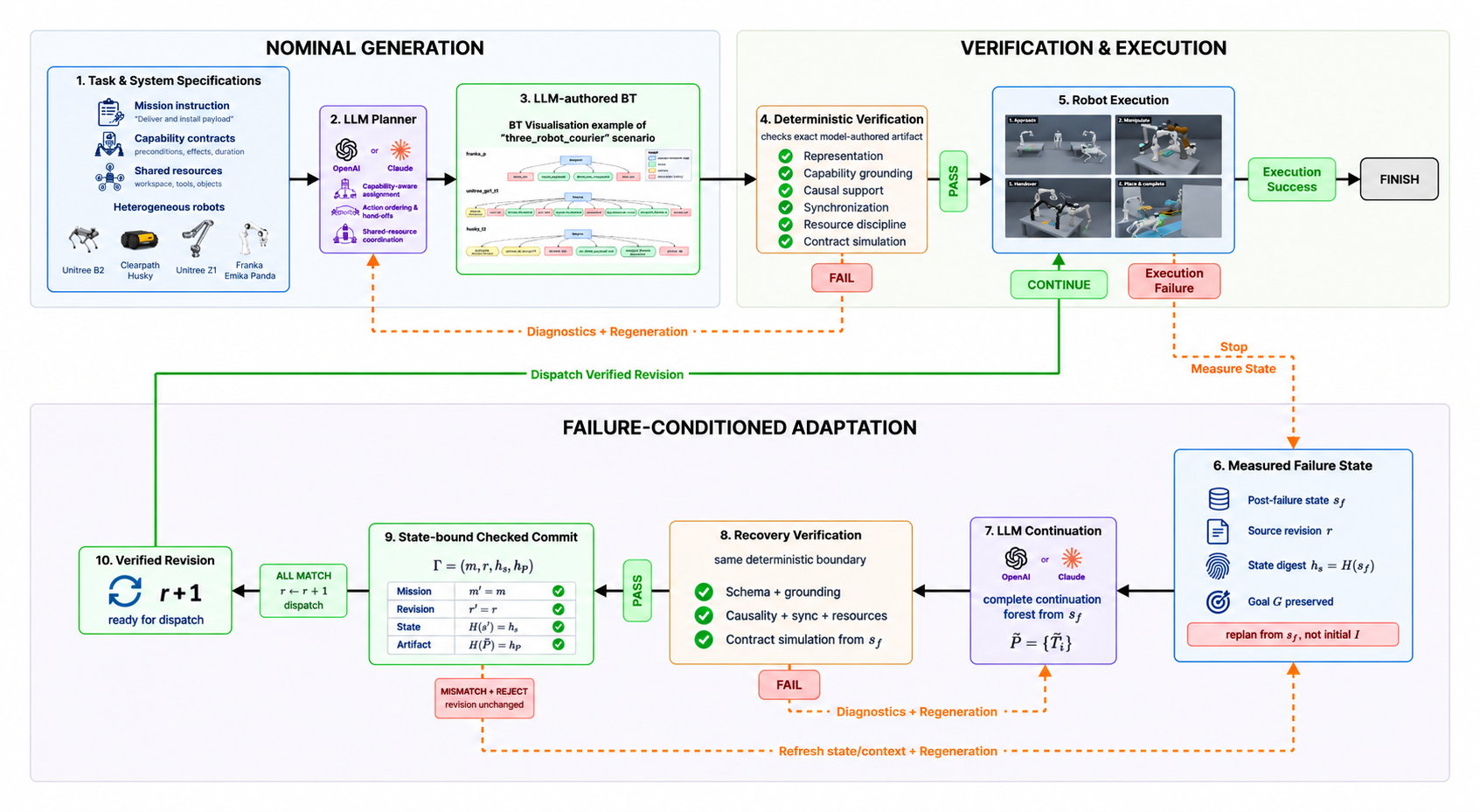}
\captionof{figure}{\method{} overview. The LLM authors complete forests;
checks return diagnostics for bounded regeneration. Commit rejection
refreshes the context within the same call budget. The diagram's $G$ is
the active contract-defined goal, preserved across retries. Nominal
verification includes independent rechecking; runtime publication and
first dispatch occur under the mission gate.}
\label{fig:visual-abstract}
\end{minipage}}

\begin{document}
\maketitle
\thispagestyle{plain}
\raggedbottom

\begin{abstract}
Heterogeneous robot teams need policies that respect capabilities,
dependencies, and resources while adapting to failures. We present
\method{}, which uses a large language model (LLM) to author complete
synchronized behavior tree (BT) forests. Static validation checks grounding,
causality, synchronization, and resources; bounded contract simulation
checks executability. Rejections trigger budgeted correction without
deterministic repair. Continuations start from measured failure states
and pursue contract-defined goals. Atomic commit checks mission,
revision, state, and artifact identity under a mission gate; rejection
refreshes context within the remaining call budget. We compare six
methods on 50 Isaac Sim tasks with ten configurations each and conduct
40 hardware trials covering thermal inspection, intervention,
obstructions, and no-anomaly monitoring. Nominal simulation completion
is 90.0\%, fault-contract success 80.0\%, and hardware success 85.0\%.
Verification, commit, and physical success remain distinct endpoints.
\end{abstract}

\par\noindent\VisualAbstract\par

\begin{figure}[H]
\centering
\includegraphics[
    width=\textwidth,
    height=2.60in,
    keepaspectratio
]{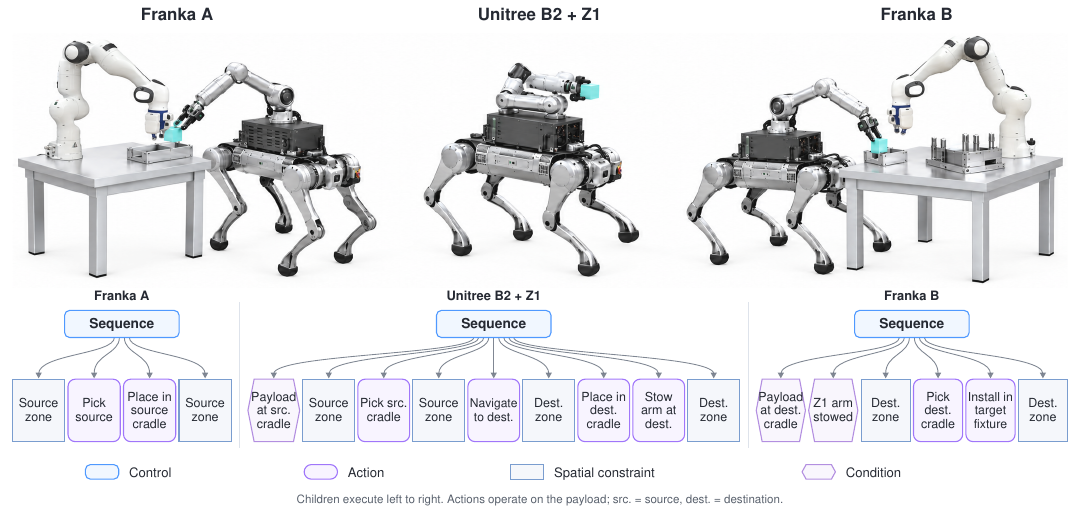}
\caption{Schematic of three-robot courier coordination. Franka A stages
a payload, a legged mobile manipulator transports it and stows its arm,
and Franka B retrieves and installs it. Place markers show spatial
constraints; predicate waits enforce inter-robot prerequisites.}
\label{fig:exampleBT}
\end{figure}

\section{Introduction}
\label{sec:introduction}

BTs support modular, reactive control~\cite{colledanchise2018bt}
and are used in LLM-based and multi-robot
planning~\cite{ao2025llmasbtplanner,cai2025mrbtp,wang2025llmhbt,borate2026comuros}.
\method{} independently checks complete model-authored policies and
matches verified replacements to their dispatch context. Contributions
are (Fig.~\ref{fig:visual-abstract}):

\begin{itemize}
\item Complete LLM-authored synchronized BT forests with deterministic
schema, capability, coordination, and bounded execution checks.
Rejected policies return to the LLM without deterministic repair.
\item State-bound continuation admission, with context and artifact
checks, executor installation, and first dispatch under one mission gate.
\item Matched admission ablations, commit stress tests, and outcome--cost
comparisons, alongside simulation and 40 hardware trials.
\end{itemize}

\section{Related Work}
\label{sec:related}

BTs compose reactive skills~\cite{iovino2022survey}; blended planning
expands unmet conditions~\cite{colledanchise2019blended}. ProgPrompt
grounds programs in available actions~\cite{singh2023progprompt}; LLM+P
uses classical planning~\cite{liu2023llmp}. ISR-LLM and LLM-as-BT-Planner
refine plans through feedback~\cite{zhou2024isrllm,ao2025llmasbtplanner}.

MRBTP coordinates capabilities through cross-tree expansion and intention
sharing~\cite{cai2025mrbtp}. Resource-aware BTs address concurrency
conflicts~\cite{colledanchise2021concurrency}; flags synchronize generated
construction-machine trees~\cite{tsutsumi2026construction}. LLM-HBT
extends trees locally or reassigns centrally~\cite{wang2025llmhbt}.

Statler maintains world state~\cite{yoneda2024statler}; REFLECT explains
failures~\cite{liu2023reflect}. DoReMi detects misalignment~\cite{guo2024doremi},
CoMuRoS triggers event-based replanning~\cite{borate2026comuros}, and RRARA
combines reaction with asynchronous reflection~\cite{zheng2026rrara}.
Conditional BTs analyze executability~\cite{giunchiglia2019conditional};
BehaVerify checks temporal properties~\cite{serbinowska2022behaverify}.
Our focus is complete-forest contract admission and atomic matching of
each replacement to its verified execution context.

\section{Method: Verified Multi-Robot BT Generation}
\label{sec:generation}

\subsection{Overview and Problem Formulation}
\label{subsec:method-overview}
\label{subsec:problem}

Algorithm~\ref{alg:method} separates LLM authorship, deterministic
validation, and state-bound admission. \emph{Verified} means passing
static checks and bounded simulation, not physical correctness.

Equation~\eqref{eq:scenario} defines the scenario:
\begin{equation}
\mathcal{S}=\langle\mathcal{E},\mathcal{R},\mathcal{Q},
\mathcal{C},\mathcal{I},\mathcal{G},\mathcal{F},u\rangle,
\label{eq:scenario}
\end{equation}
with typed entities $\mathcal E$, robots $\mathcal R$, capacity-limited
resources $\mathcal Q$, capability libraries $\mathcal C=\{\mathcal C_i\}$,
grounded initial/goal predicates $\mathcal I,\mathcal G$, fault contracts
$\mathcal F$, and instruction $u$. Capabilities declare typed parameters,
preconditions, add/delete effects, resources, duration, and timeout.
Nominal execution targets $\mathcal G$ from $\mathcal I$; fault contracts
fix observation-dependent recovery affordances and permitted terminal
outcomes, including quarantine or justified rejection. The LLM cannot
redefine these contracts.

\subsection{LLM-Generated Coordination Forest}
\label{subsec:artifact}

The LLM returns the forest in Eq.~\eqref{eq:artifact}:
\begin{equation}
\mathcal{P}=\langle m,\{T_i\mid i\in\mathcal{R}\}\rangle,
\label{eq:artifact}
\end{equation}
where $m$ identifies the mission and $T_i$ is robot $i$'s complete BT.
Nodes return \textsc{Success}, \textsc{Failure}, or \textsc{Running}.
Forests contain grounded actions/conditions, bounded \texttt{WaitFor}
leaves, and resource acquisition/release. Sequence/Fallback retain the
running child; ReactiveSequence restarts at its first child. Parallel
latches completed children until its success threshold is met. Every leaf has
unique node/task IDs and model provenance. The model authors all
assignments and coordination; checks never rewrite them.

Figure~\ref{fig:exampleBT} illustrates inter-robot dependencies: the
courier waits for payload availability, while the receiver checks
arrival and arm stowage before retrieval.

\subsection{Static Validation}
\label{subsec:static-validation}

\begin{table}[!t]
\centering
\footnotesize
\renewcommand{\arraystretch}{1.08}
\setlength{\tabcolsep}{3pt}
\begin{tabularx}{\columnwidth}{
    @{}
    >{\raggedright\arraybackslash}p{.28\columnwidth}
    >{\raggedright\arraybackslash}X
    @{}
}
\toprule
Check & Requirement \\
\midrule
Representation &
Schema, mission, required fields, unique IDs, supported nodes, provenance. \\
Grounding &
Valid ownership, capabilities, resources, types, predicates, constants. \\
Causality &
Initial/generated goal and precondition support in valid local order. \\
Synchronization &
Bounded waits, valid producers, acyclic dependencies. \\
Resources &
Capacity, acquisition before use, valid release, no leaks or cyclic acquisition. \\
Execution &
No precondition failure, timeout, deadlock, resource misuse, or unmet goals. \\
\bottomrule
\end{tabularx}
\caption{Deterministic checks on the generated forest.}
\label{tab:validation}
\end{table}

\begin{figure}[!tbp]
\centering
\includegraphics[
    width=\columnwidth,
    height=3.5in,
    keepaspectratio
]{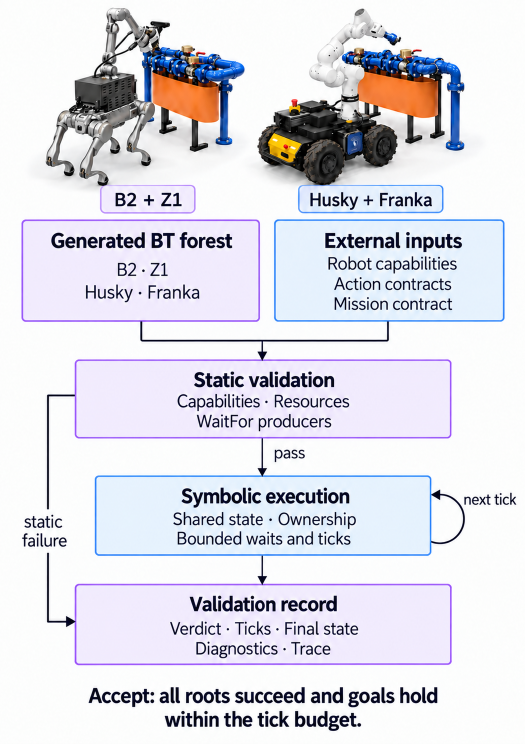}
\caption{Deterministic validation of a generated BT forest. Declared
contracts support static checks and bounded symbolic execution;
acceptance requires every root to succeed and all goals to hold within
the tick budget. Robot renderings show the platform configuration.}
\label{fig:validator-architecture}
\end{figure}

Table~\ref{tab:validation} and Fig.~\ref{fig:validator-architecture}
summarize validation. Goals/preconditions need initial or producer
support; cross-robot consumers need earlier exact waits and declared
producers. Leaf-order checks track support and ownership, rejecting
invalid acquisition/release, leaks, and cycles without repair. Structural
checks can reject executable forests; simulation checks selected branches,
delete effects, and resource interactions.

\subsection{Contract Simulation and Bounded Correction}
\label{subsec:contract-simulation}

A tick visits roots in canonical robot-ID order, exposing completed
effects to later roots. Each robot completes at most one symbolic action
per tick. Contracts specify integer durations and finite action/wait/
acquisition bounds. Wait timers persist while running and reset on
reactivation; actions fail on false preconditions. Release or a declared
abort updates ownership. The simulator rejects invariant violations
and blocked dependency components without a live producer/release path,
excluding actions still progressing. Admission requires successful roots,
goals, and resource release within $B=200$ ticks:

\begin{equation}
\mathsf{A}_B(\mathcal{S},\mathcal{P})
=\mathsf{V}(\mathcal{S},\mathcal{P})\land
\mathsf{X}_B(\mathcal{S},\mathcal{P}),
\label{eq:admission}
\end{equation}
where $\mathsf{V}$ denotes static acceptance and $\mathsf{X}_B$ successful
execution within $B$ ticks. Acceptance covers the checked run, not all
schedules, disturbances, or physical realizations.

With LLM $M$, fixed schema/rules, and context $z$ (empty for nominal
planning), candidates follow:
\begin{equation}
\begin{aligned}
\mathcal{P}_0 &= M(\mathcal{S},z,\bot,\emptyset), \\
\mathcal{P}_{k+1} &= M(\mathcal{S},z,\mathcal{P}_k,D_k),
\end{aligned}
\label{eq:correction}
\end{equation}
where $D_k$ gives rejection diagnostics. Each call requests one forest;
checks make no calls. With $K=2$ corrections, $C=K+1=3$ bounds all calls,
including malformed responses, API failures, and transport retries.
Cancellation records consumed calls. The first accepted nominal artifact
is independently re-parsed, checked, and simulated before dispatch.
Exhaustion or failed recheck means non-admission, not infeasibility.

\section{State-Bound Runtime Adaptation}
\label{sec:runtime}

% Preserve the original figure queue.
\begin{figure}[!tbp]
\centering
\includegraphics[width=\textwidth]
{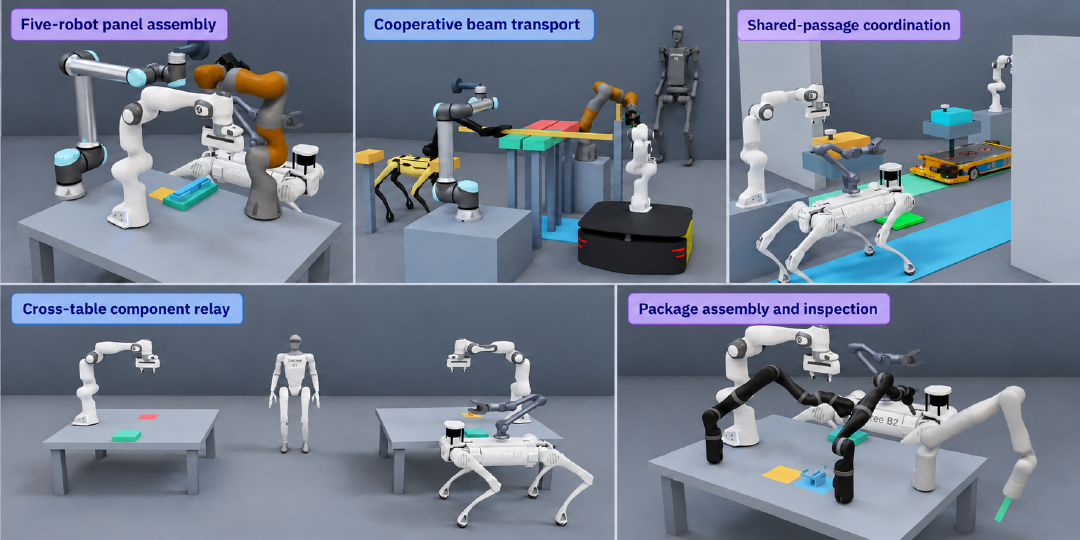}
\caption{Representative Isaac Sim tasks: assembly, cooperative transport,
shared-passage coordination, and cross-table component relay. All 50
suite tasks use ten configurations per method.}
\label{fig:isaac-scenarios}
\end{figure}

\begin{figure}[!tbp]
\centering
\includegraphics[width=0.90\textwidth]
{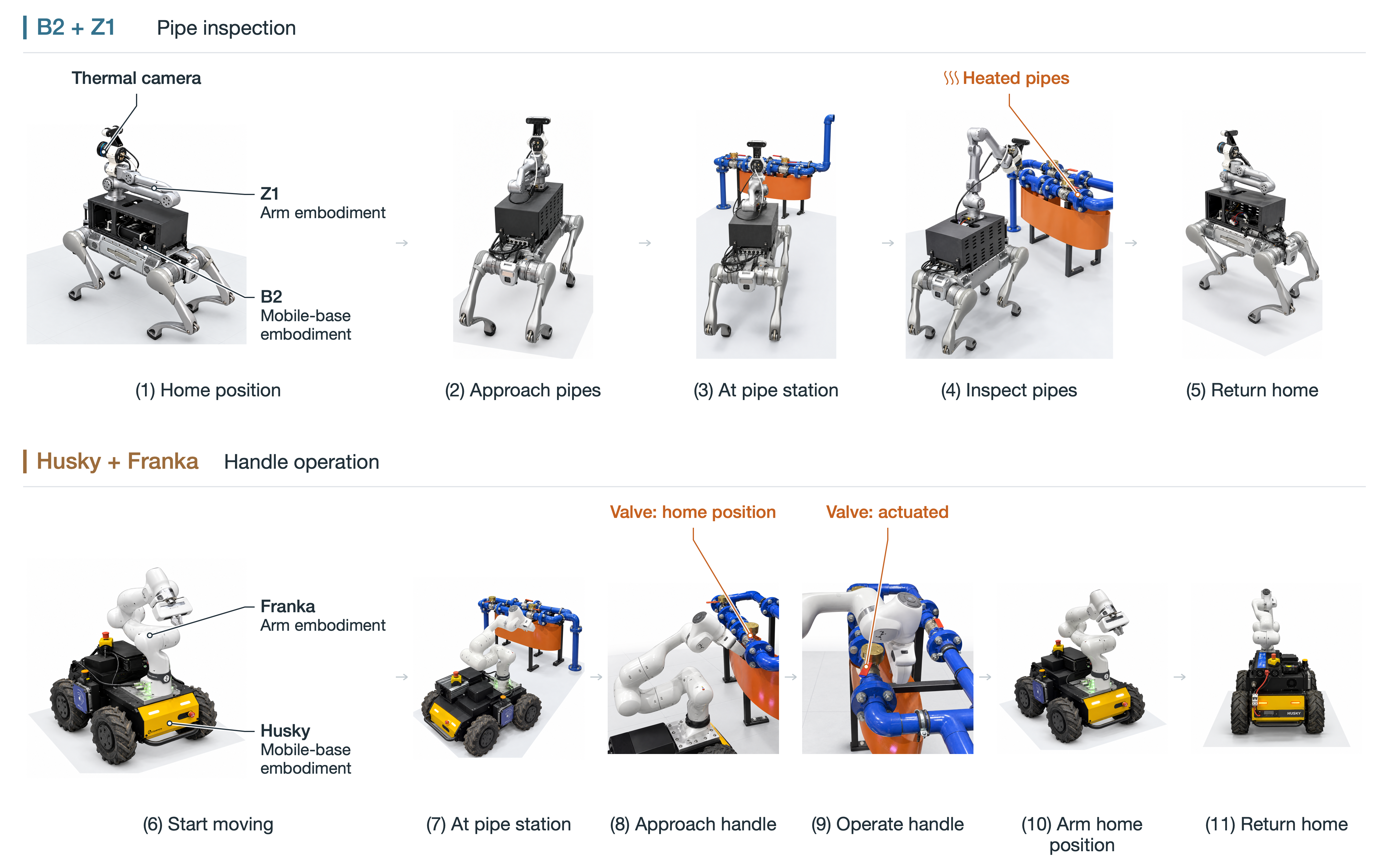}
\caption{Hardware inspection and intervention sequence using B2--Z1
(top) and Husky A300--Franka FR3 (bottom).}
\label{fig:real-experiment}
\end{figure}

\begin{figure}[!tbp]
\centering
\includegraphics[width=0.90\textwidth]
{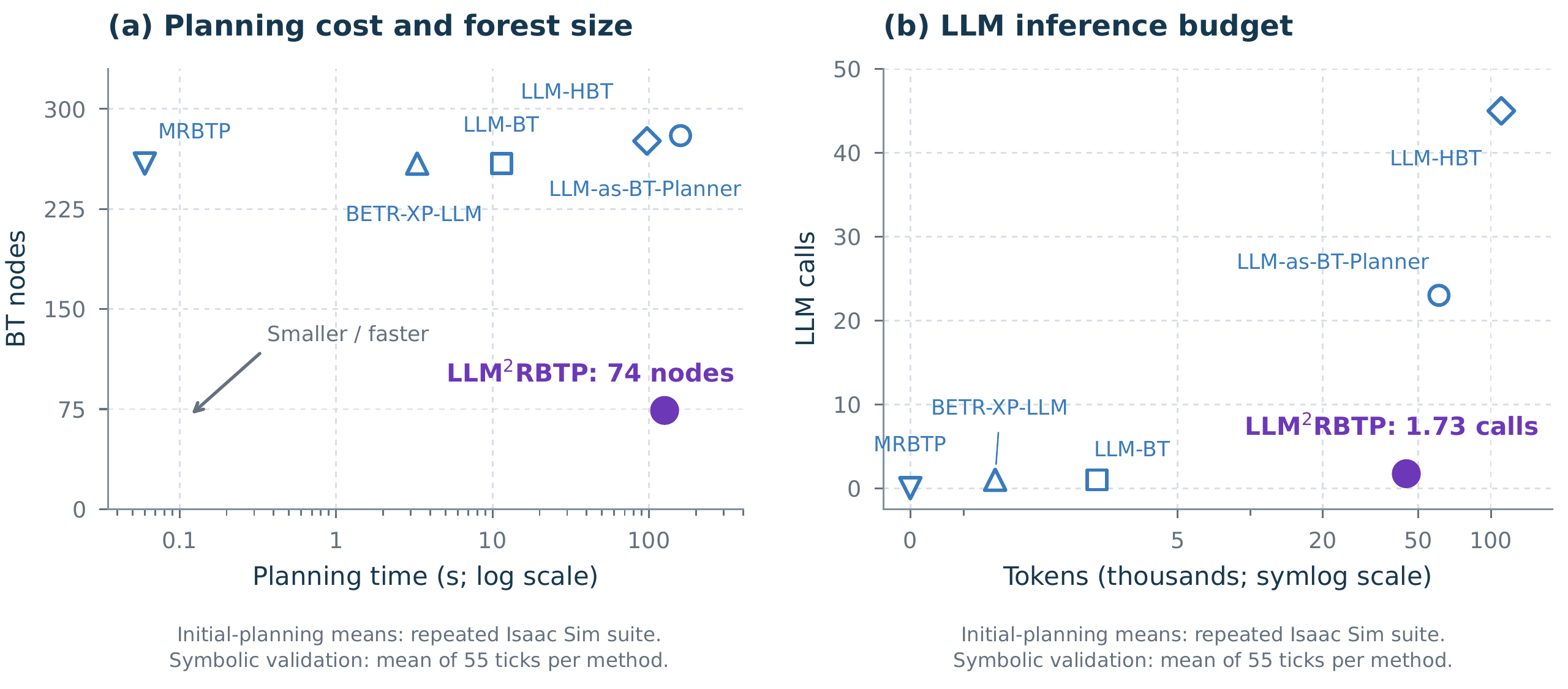}
\caption{Initial-planning comparison across the six methods in
Table~\ref{tab:baseline-comparison}.
(a) Planning time versus total team BT nodes, with a logarithmic time axis.
(b) LLM calls versus tokens; token spacing is linear up to 5,000 and
logarithmic above. Purple denotes \method{} and blue denotes baselines.
Costs include all scored planning requests; forest size is conditional
on admission.}
\label{fig:baseline-planning}
\label{fig:baseline-tradeoffs}
\label{fig:baseline-cost}
\label{fig:baseline-budget}
\end{figure}

\begin{figure}[!tbp]
\centering
\includegraphics[
    width=0.82\textwidth,
    trim=0 23.2bp 0 0,
    clip
]{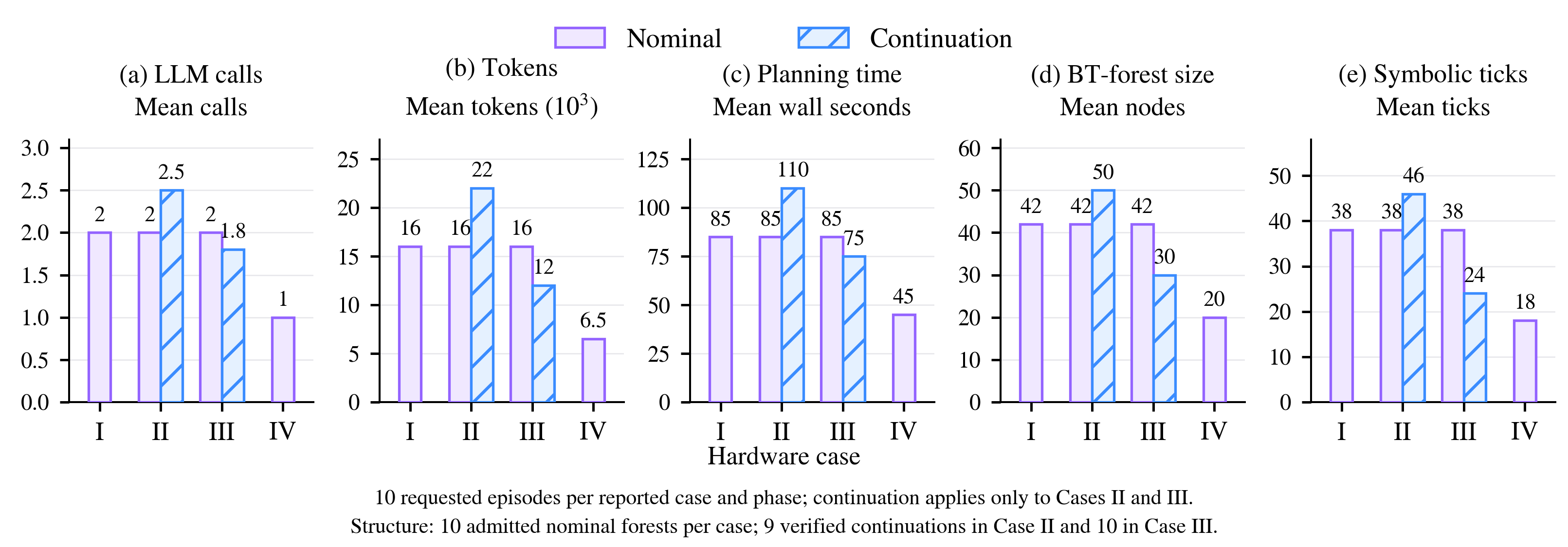}
\caption{Hardware planning means: (a) LLM calls, (b) tokens in thousands,
(c) wall-clock planning time, (d) BT nodes, and (e) symbolic ticks.
Purple: nominal phase; hatched blue: continuation. Costs include failed
requests; structure is conditional on admission or verification.}
\label{fig:hardware-planning-metrics}
\end{figure}

\begin{table}[!t]
\centering\footnotesize
\refstepcounter{algorithm}\label{alg:method}
\hrule\smallskip
\textbf{Algorithm \thealgorithm. Budgeted generation and runtime replacement}\par
\smallskip\hrule\smallskip
\begin{minipage}{\columnwidth}
\textbf{Inputs:} $\mathcal S,m,C=K+1,B$. Budget $b$ is passed by reference;
$v$ enables nominal rechecking. Failed admission returns $\bot$.
\end{minipage}\par\smallskip
\setcounter{algline}{0}
\renewcommand{\arraystretch}{1.02}
\begin{tabular}{@{}r@{\hspace{.4em}}p{\dimexpr\columnwidth-1.9em\relax}@{}}
\algstep & \textbf{function} $\operatorname{Propose}(\mathcal S,z,b,v)$ \\
\algstep & \quad $\mathcal P\gets\bot$; $D\gets\emptyset$ \\
\algstep & \quad \textbf{while} $b>0$ and not cancelled \textbf{do} \\
\algstep & \qquad $b\gets b-1$; $\mathcal P\gets M(\mathcal S,z,\mathcal P,D)$ \\
\algstep & \qquad $D\gets\operatorname{StaticCheck}(\mathcal S,\mathcal P)$ \\
\algstep & \qquad \textbf{if} $D=\emptyset$: $D\gets\operatorname{Simulate}_B(\mathcal S,\mathcal P)$ \\
\algstep & \qquad \textbf{if} $D=\emptyset$ and $v$: independently re-parse and repeat both checks; return $\bot$ on failure. \\
\algstep & \qquad \textbf{if} $D=\emptyset$ \textbf{return} $\mathcal P$ \\
\algstep & \quad \textbf{end while}; \textbf{return} $\bot$ \\
\algstep & $b\gets C$; $\mathcal P\gets\operatorname{Propose}(\mathcal S,\emptyset,b,\mathrm{true})$ \\
\algstep & \textbf{if} $\mathcal P=\bot$ return $\bot$; else dispatch exact $\mathcal P$. \\
\algstep & \textbf{on} replacement fault $f$: fence dispatch, halt, acknowledge outstanding actions; fix contract goal $\mathcal G_f$; $b\gets C$. \\
\algstep & \textbf{while} $b>0$ and mission $m$ active \textbf{do} \\
\algstep & \quad Under $L_m$, capture $C_f$ and installed $\mathcal P$; release; form $\mathcal S_f$ from $s_f,\mathcal G_f$. \\
\algstep & \quad $\widetilde{\mathcal P}\gets\operatorname{Propose}(\mathcal S_f,(f,\mathcal P),b,\mathrm{false})$; if $\bot$, break. \\
\algstep & \quad Bind $\Gamma$; prepare immutable executor without effects; abort on preparation failure. \\
\algstep & \quad Acquire $L_m$; re-read and test Eq.~\eqref{eq:commit-condition}. \\
\algstep & \quad \textbf{if} pass: atomically publish executor, $r+1$, and first dispatch; release $L_m$; return $\widetilde{\mathcal P}$. \\
\algstep & \quad Release $L_m$; discard executor/certificate; retry without resetting $b$. \\
\algstep & \textbf{end while}; remain halted; return $\bot$. \\
\end{tabular}\par\smallskip
API/parse failures consume calls and return diagnostics. All writers and
dispatchers obey $L_m$; rejected attempts publish nothing.
\par\smallskip\hrule
\end{table}

\subsection{Failure State and Recovery Context}
\label{subsec:failure-state}

Replacement halts execution; existing-BT responses need no episode.
Scenario $\mathcal S_f$ starts from measured $s_f$ with $\mathcal G_f$
fixed by $\mathcal F$: recovery retains $\mathcal G$; quarantine/rejection
uses its terminal criteria. The LLM cannot relax goals, and exhausted
retries do not justify rejection. The context is:
\begin{equation}
C_f=\langle m,r,h_s\rangle,\qquad h_s=H(s_f),
\label{eq:revision-context}
\end{equation}
where $r$ is the installed revision. Canonical state includes grounded
predicates, relevant locations, robot/action status, resource owners,
completed effects, and active waits/deadlines. Fence old dispatch and
acknowledge outstanding actions before capture under $L_m$; sensor,
timer, and completion updates use the same gate. Planning releases it,
so context may change. Contracts and schema remain fixed.

\subsection{LLM-Generated Continuation Forest}
\label{subsec:continuation}

From $\mathcal S_f$, the fault observation, and the installed forest, the LLM
authors a complete continuation $\widetilde{\mathcal P}$ in the format
of Eq.~\eqref{eq:artifact}. Starting from $s_f$ avoids replaying completed
actions. Equations~\eqref{eq:correction} and~\eqref{eq:admission} apply
without advancing $r$. The certificate binds context and accepted artifact:

\begin{equation}
\Gamma=\langle m,r,h_s,h_P\rangle,\qquad
h_P=H(\widetilde{\mathcal{P}}).
\label{eq:revision-certificate}
\end{equation}

\subsection{Checked Revision Commit}
\label{subsec:revision-commit}

Prepare a faithful immutable executor from
Eq.~\eqref{eq:revision-certificate}, without commands or state effects.
Acquire $L_m$, shared by all writers/dispatchers, and re-read:

\begin{equation}
m'=m,\quad r'=r,\quad H(s')=h_s,\quad
H(\widetilde{\mathcal{P}}')=h_P,
\label{eq:commit-condition}
\end{equation}
where primes denote current values. Mismatch discards the executor/certificate;
release the gate, refresh context, and regenerate while calls remain.
Corrections and refreshes share three calls; $\mathcal G_f$ remains fixed.
Mission change cancels the episode; exhaustion leaves the team halted.
A rejected attempt never advances $r$ or dispatches its candidate.

Success atomically publishes the executor, $r+1$, and first dispatch
under $L_m$, without interleaving or partial visibility. Later dispatch
rejects superseded revisions. Dispatch authorizes/enqueues work;
physical completion is asynchronous.

\subsection{Admission Guarantee}
\label{subsec:admission-guarantee}

Assume consistent snapshots, fixed contracts, trusted certificates,
canonical serialization without relevant digest collisions, faithful
immutable executors, and gate-compliant writers/dispatchers. A successful
commit then installs an admitted continuation whose source context
matches the current mission, revision, and represented state.

\emph{Argument.} Equation~\eqref{eq:revision-certificate} binds acceptance
to context and artifact. Equation~\eqref{eq:commit-condition} checks both
while $L_m$ excludes updates; immutability and atomic publication preserve
them through first-dispatch authorization. Each retry needs a fresh
certificate. This proves neither physical completion nor post-release
stability; the budget ensures termination, not recovery.

\section{Experimental Evaluation}
\label{sec:evaluation}

\subsection{Evaluation Questions and Simulation Protocol}
\label{subsec:rq}
\label{subsec:environments}
\label{subsec:scenarios}

We assess contract/context errors (RQ1), valid commits and recovery (RQ2),
outcome--latency tradeoffs (RQ3), and reproducibility (RQ4).

The Isaac Sim suite contains 36 nominal (SAT), ten forced-failure (FAIL),
two infeasible (UNSAT), and two development (DEV) tasks. Each uses ten
seeded start/goal configurations preserving capabilities, dependencies,
and its designated fault or infeasibility. Each of the six methods uses
the same 500 task--configuration pairs, yielding 3,000 trials: 2,880 scored
and 120 DEV. UNSAT may terminate without dispatch.

Teams of three to five fixed/mobile manipulators, logistics platforms,
and humanoids perform handoffs, assembly, transport, inspection, and
shared-resource tasks (Fig.~\ref{fig:isaac-scenarios}). Faults affect
grasps, supplies, temperature, tools, passages, support, or sensing.
Eight FAIL tasks require recovery; \texttt{FAIL04} requires quarantine;
\texttt{FAIL10} permits alternate inspection or justified rejection.
Initial and fault episodes have separate $C=3$ budgets, shared by
corrections and refreshes. Simulation uses $B=200$ ticks; physical
deadlines are separate contract parameters.

\subsection{Hardware Setup and Trial Protocol}
\label{subsec:hardware}
\label{subsec:hardware-setup}
\label{subsec:hardware-cases}

B2--Z1 carries a thermal camera for pipe inspection; Husky A300--Franka
FR3 removes obstructions and closes valves (Fig.~\ref{fig:real-experiment}).
Four conditions use ten distinct seeded layouts/start--goal configurations
each, totaling 40 trials. Seeds identify layouts, not deterministic sensing
or human motion.

\textbf{I, heating anomaly:} thermal observations trigger a verified
valve-maintenance forest. \textbf{II, object obstruction:} a continuation
relocates the object before intervention. \textbf{III, person obstruction:}
a bounded wait-and-repeat continuation resumes after clearance.
\textbf{IV, no anomaly:} strict success requires no false alarm,
unnecessary maintenance assignment, or valve actuation.

The exact verified forests execute without repair; Cases II--III use
the commit protocol in Sec.~\ref{subsec:revision-commit}. Records link
observations, forests, verification, commit, and terminal outcomes.

\subsection{Metrics and Success Criteria}
\label{subsec:metrics}
\label{subsec:hardware-metrics}

Costs include API calls, input-plus-output tokens, and request-to-terminal
wall time, including failures, corrections, and checks. Initial and
continuation episodes are separate; hardware interpretation differs from
forest generation. Nodes and symbolic ticks are conditional on admission or
verification, even if commit is rejected. Eligible task means are:
\begin{equation}
\bar{x}=\frac{1}{|\mathcal{T}|}\sum_{j\in\mathcal{T}}
\frac{1}{n_j}\sum_{i=1}^{n_j}x_{ji},
\label{eq:metric-aggregation}
\end{equation}
where $n_j>0$ counts eligible episodes. Initial costs use 48 scored tasks;
structure uses admitted forests from 46 executable tasks. DEV is separate.
Continuation costs pool requests; structure averages verified-forest task
means. Hardware uses condition/phase means.

First/final acceptance distinguish initial candidates from correction.
Physical completion must meet terminal conditions within its deadline;
FAIL uses recovery/quarantine/rejection contracts. UNSAT recognition
requires an explicit contradiction, beyond non-admission. Detection uses
injected faults; false alarms use nominal trials.

Execution time averages successful-run task means in simulator seconds,
excluding LLM pauses. Hardware mission time spans approach to decision;
detection spans fault onset to monitor; replanning spans request to
verified candidate; fault-to-terminal spans onset to outcome. Simulator
and wall-clock durations are never added.

\subsection{Controlled Ablation Protocol}
\label{subsec:ablations}

Ten fault tasks with ten configurations share forests, snapshots,
observations, and contracts; external triggers isolate recovery from
detection. Variants use existing BTs (E), schema checks (S), static
checks without simulation (V), verification with unchecked installation
(U), non-atomic recheck (N), or the full system (F). S/V retain the gate.
Candidate replay isolates rejection; matched regeneration tests feedback
within three calls. All 100 snapshots enter outcome/invalid-dispatch
denominators, including non-admission.

\subsection{Commit Stress Tests and Records}
\label{subsec:commit-tests}

U/N/F share candidates and schedules. Barrier-controlled tests isolate
unchanged contexts, binding mismatches, delayed updates/completions,
check/install races, and obsolete commands. Rejection, valid commits,
refresh recovery, halts, and overhead are separate endpoints. All variants
retain revision tags; recovery never erases invalid dispatch.

Episode/attempt IDs link configurations, model/API settings, schema/
contracts, canonical snapshots/artifacts, calls/tokens, diagnostics,
remaining budget, ticks, commit reason, dispatch tags, and outcome.
Monotonic timestamps retain clock domains and timeout/cancellation
reasons. The statistical protocol specifies paired task means and a task
bootstrap retaining configurations/variants together (10,000 resamples;
seed 0; 95\% percentile intervals); hardware uses 95\% Wilson intervals.
Brackets in Tables~\ref{tab:simulation-outcomes}--\ref{tab:recovery-comparison}
give 95\% intervals. Timing records retain denominators and censoring rules.

\subsection{Baseline Configuration}
\label{subsec:baselines}

Baselines are LLM-as-BT-Planner~\cite{ao2025llmasbtplanner},
LLM-BT~\cite{zhou2024llmbt}, BETR-XP-LLM~\cite{styrud2025betr},
LLM-HBT~\cite{wang2025llmhbt}, and MRBTP~\cite{cai2025mrbtp}.
LLM-based methods use \code{gpt-5.6-sol}~\cite{openai2026gpt56sol}
with default temperature; LLM-BT also uses DistilBERT~\cite{sanh2019distilbert}.
MRBTP's LLM plugin is disabled. Native procedures remain unchanged;
our variants have the three-call cap. Recovery compares LLM-HBT and
state-adapted MRBTP; adapter/translation time counts. Manifests retain
reasoning effort, output limits, request dates, and model/API versions.

\section{Results}
\label{sec:results}

\subsection{Simulation Outcomes and Failure Analysis}
\label{subsec:simulation-results}
\label{subsec:failure-analysis}

Nominal acceptance is 280/360 (77.8\%) initially and 340/360 (94.4\%)
after 45 one-round and 15 two-round acceptances. Completion reaches
324/360 (90.0\%; 95.3\% of admissions; Table~\ref{tab:simulation-outcomes}).
The 36 failures comprise 20 non-admissions and 16 incomplete executions.
False alarms affect 18/360 nominal trials (5.0\%); four trigger
unnecessary replanning (1.1\%).

\begin{table}[!t]
\centering\footnotesize
\setlength{\tabcolsep}{2pt}
\renewcommand{\arraystretch}{1.06}
\begin{adjustbox}{max width=\linewidth}
\begin{tabular*}{\columnwidth}{@{\extracolsep{\fill}}lrrrr@{}}
\toprule
Group & $n$ & Admit (\%) & Outcome (\%) & Exec. (s) \\
\midrule
SAT & 360 & \ci{94.4}{91.6--96.4} & \ci{90.0}{86.5--92.7} & \ci{143.2}{131.5--154.9} \\
FAIL & 100 & \ci{100.0}{96.3--100.0} & \ci{80.0}{71.1--86.7} & \ci{199.5}{168.6--230.4} \\
UNSAT & 20 & \ci{0.0}{0.0--16.1} & \ci{90.0}{69.9--97.2} & -- \\
DEV & 20 & \ci{100.0}{83.9--100.0} & \ci{100.0}{83.9--100.0} & \ci{70.0}{45.7--94.3} \\
\bottomrule
\end{tabular*}
\end{adjustbox}
\caption{Simulation outcomes with 95\% intervals. Outcome: completion
(SAT/DEV), fault-contract success (FAIL), or infeasibility recognition
(UNSAT). Exec.: simulator seconds conditional on outcome; DEV is unscored.}
\label{tab:simulation-outcomes}
\end{table}

All 100 FAIL trials reach fault injection. Of 96 detections, 26 use
existing-BT responses (24 outcomes); 70 request replacement (64 verified,
62 committed, 56 outcomes). Thus 80/100 meet their contracts: 64/80
recoveries, 9/10 quarantines (\texttt{FAIL04}), and 7/10 outcomes in
\texttt{FAIL10} (five alternate inspections, two justified rejections).
Mission completion (69) differs from required diversion/rejection (11).
The 20 failures comprise four missed detections, two failed existing-BT
responses, six unverified replacements, two uncommitted continuations,
and six post-commit failures. UNSAT has 20 non-admissions but 18 explicit
recognitions; DEV has 19 first-pass and 20 final admissions/completions.

\subsection{Ablation Results: Contract Errors and Recovery}
\label{subsec:ablation-results}

Table~\ref{tab:component-ablation} pairs outcomes with contract/context
errors over 100 matched snapshots. Controls separate unsupported actions,
missing producers, branch-dependent precondition/resource failures, and
context invalidation. E retains fallback/wait behavior. These externally
triggered trials differ from 70 monitor-selected replacements and 80/100
end-to-end outcomes; rejection alone is not useful recovery.

\begin{table}[!t]
\centering\footnotesize
\setlength{\tabcolsep}{2pt}
\renewcommand{\arraystretch}{1.06}
\begin{adjustbox}{max width=\linewidth}
\begin{tabular*}{\columnwidth}{@{\extracolsep{\fill}}lrrrr@{}}
\toprule
Variant & O & I & S & Time \\
\midrule
E & 28\,[{\scriptsize 20.1--37.5}] & 0\,[{\scriptsize 0.0--3.7}] & 0\,[{\scriptsize 0.0--3.7}] & -- \\
S & 55\,[{\scriptsize 45.2--64.4}] & 18\,[{\scriptsize 11.7--26.7}] & 0\,[{\scriptsize 0.0--3.7}] & 18/44 \\
V & 68\,[{\scriptsize 58.3--76.3}] & 8\,[{\scriptsize 4.1--15.0}] & 0\,[{\scriptsize 0.0--3.7}] & 46/92 \\
U & 74\,[{\scriptsize 64.6--81.6}] & 0\,[{\scriptsize 0.0--3.7}] & 12\,[{\scriptsize 7.0--19.8}] & 109/158 \\
N & 79\,[{\scriptsize 70.0--85.8}] & 0\,[{\scriptsize 0.0--3.7}] & 4\,[{\scriptsize 1.6--9.8}] & 110/159 \\
F & 84\,[{\scriptsize 75.6--89.9}] & 0\,[{\scriptsize 0.0--3.7}] & 0\,[{\scriptsize 0.0--3.7}] & 122/176 \\
\bottomrule
\end{tabular*}
\end{adjustbox}
\caption{Matched ablation on 100 fault states; variants in
Sec.~\ref{subsec:ablations}. O/I/S: outcome and contract/context errors
(\% [95\% intervals]); time: median/p95 (s).}
\label{tab:component-ablation}
\end{table}

\subsection{Comparative Outcomes and Planning Cost}
\label{subsec:group-planning}
\label{subsec:generation-results}

\begin{table}[!tbp]
\centering\footnotesize
\setlength{\tabcolsep}{1.5pt}
\renewcommand{\arraystretch}{1.06}
\begin{adjustbox}{max width=\linewidth}
\begin{tabular}{@{}lrrrrrrr@{}}
\toprule
Approach & Calls & Tokens & Time & Nodes & Ticks & Admit (\%) & Complete (\%) \\
\midrule
LLM-as-BT-Planner
& $23.0\!\pm\!1.6$
& $60.9\!\pm\!4.4$
& $159.0\!\pm\!11.2$
& $280.0\!\pm\!12.0$
& $55.0\!\pm\!2.0$
& 92.6\,[{\scriptsize 89.8--94.7}]
& 85.0\,[{\scriptsize 80.9--88.3}] \\
LLM-BT
& 1
& $3.5\!\pm\!0.2$
& $11.4\!\pm\!0.8$
& $259.0\!\pm\!11.0$
& $55.0\!\pm\!2.0$
& 90.0\,[{\scriptsize 86.9--92.4}]
& 83.3\,[{\scriptsize 79.1--86.8}] \\
BETR-XP-LLM
& 1
& $1.59\!\pm\!0.11$
& $3.3\!\pm\!0.2$
& $259.0\!\pm\!11.0$
& $55.0\!\pm\!2.0$
& 91.5\,[{\scriptsize 88.6--93.7}]
& 86.1\,[{\scriptsize 82.2--89.3}] \\
LLM-HBT
& $45.0\!\pm\!3.2$
& $110.5\!\pm\!7.9$
& $97.1\!\pm\!6.9$
& $276.0\!\pm\!12.0$
& $55.0\!\pm\!2.0$
& 96.1\,[{\scriptsize 93.9--97.5}]
& 90.6\,[{\scriptsize 87.1--93.2}] \\
MRBTP
& 0
& 0
& $0.060\!\pm\!0.004$
& $259.0\!\pm\!11.0$
& $55.0\!\pm\!2.0$
& 97.8\,[{\scriptsize 96.0--98.8}]
& 91.1\,[{\scriptsize 87.7--93.6}] \\
\method{}
& $1.73\!\pm\!0.12$
& $44.5\!\pm\!3.2$
& $125.8\!\pm\!8.9$
& $74.0\!\pm\!3.0$
& $55.0\!\pm\!2.0$
& 95.7\,[{\scriptsize 93.4--97.2}]
& 90.0\,[{\scriptsize 86.5--92.7}] \\
\bottomrule
\end{tabular}
\end{adjustbox}
\caption{Initial planning: costs use 480 requests across 48 tasks;
structure is conditional on admission in 46 executable tasks.
Means $\pm$ 95\% half-widths; tokens in thousands, time in seconds.
Admission (460 executable trials) and completion (360 nominal trials)
are percentages [95\% intervals].}
\label{tab:baseline-comparison}
\end{table}

Tables~\ref{tab:baseline-comparison}--\ref{tab:planning-groups} give initial
means. SAT/FAIL/UNSAT/DEV use 360/100/20/20 cost episodes and 340/100/0/20
admitted forests. The 70 fault-continuation requests average 2.60 calls,
30,750 tokens, and 125.2\,s; 64 verified forests average 55.5 nodes and
40.4 ticks across tasks. Four unnecessary nominal replans are excluded.

\begin{table}[!t]
\centering\footnotesize
\setlength{\tabcolsep}{2pt}
\renewcommand{\arraystretch}{1.06}
\begin{adjustbox}{max width=\linewidth}
\begin{tabular*}{\columnwidth}{@{\extracolsep{\fill}}lrrrrr@{}}
\toprule
Group & Calls & Tokens & Time & Nodes & Ticks \\
\midrule
SAT & \ci{1.32}{1.21--1.43} & \ci{44.6}{41.0--48.3}
& \ci{126.1}{115.8--136.4} & \ci{74.1}{70.5--77.7} & \ci{55.1}{52.4--57.8} \\
FAIL & \ci{2.99}{2.53--3.00} & \ci{44.3}{37.5--51.2}
& \ci{125.2}{105.8--144.6} & \ci{73.5}{66.7--80.3} & \ci{54.6}{49.5--59.7} \\
UNSAT & \ci{2.90}{1.90--3.00} & \ci{43.4}{28.4--58.5}
& \ci{122.7}{80.2--165.2} & -- & -- \\
DEV & \ci{1.10}{1.00--1.48} & \ci{44.5}{29.1--60.0}
& \ci{125.8}{82.2--169.4} & \ci{56.0}{44.4--67.6} & \ci{41.5}{32.9--50.1} \\
\bottomrule
\end{tabular*}
\end{adjustbox}
\caption{Initial-planning means with 95\% intervals. Costs include all
requests; nodes/ticks are conditional on admission. Tokens in thousands;
time in wall-clock seconds.}
\label{tab:planning-groups}
\end{table}

Table~\ref{tab:baseline-comparison} and Fig.~\ref{fig:baseline-planning}
show smaller admitted forests but slower planning than MRBTP and the
one-call baselines. Admission/completion denominators contextualize
compactness, which also depends on behavior coverage and MRBTP's backup
structures; all methods average 55 symbolic ticks.

Table~\ref{tab:recovery-comparison} compares matched-state outcomes and
latency. MRBTP+R rebuilds from the changed state through an explicit
adapter; LLM-HBT retains native extension/reassignment. All requests count,
including termination at a shared 180\,s planning deadline. Physical
deadlines remain task-defined.

\begin{table}[!t]
\centering\footnotesize
\setlength{\tabcolsep}{2pt}
\renewcommand{\arraystretch}{1.06}
\begin{adjustbox}{max width=\linewidth}
\begin{tabular*}{\columnwidth}{@{\extracolsep{\fill}}lrrrrr@{}}
\toprule
Planner & O & I & S & Time & Calls \\
\midrule
MRBTP+R & \ci{78}{68.9--85.0} & \ci{3}{1.0--8.5}
& \ci{5}{2.2--11.2} & 0.8/1.6 & 0 \\
LLM-HBT & \ci{77}{67.8--84.2} & \ci{4}{1.6--9.8}
& \ci{6}{2.8--12.5} & 94/151 & \ci{24.00}{20.28--27.72} \\
\method{} & \ci{84}{75.6--89.9} & \ci{0}{0.0--3.7}
& \ci{0}{0.0--3.7} & 122/176 & \ci{2.60}{2.20--3.00} \\
\bottomrule
\end{tabular*}
\end{adjustbox}
\caption{Recovery on 100 common fault states. O/I/S: outcome,
contract-invalid dispatch, invalid-context dispatch (\%, with 95\%
intervals). Time: median/p95 (s). Calls include all regeneration requests.}
\label{tab:recovery-comparison}
\end{table}

\subsection{Hardware Outcomes and Planning}
\label{subsec:hardware-results}
\label{subsec:hardware-planning}

Hardware achieves 34/40 required outcomes: 25/30 valve closures and
9/10 strict no-anomaly controls (Table~\ref{tab:hardware-results}).
Thermal detection succeeds in 29/30 trials (9, 10, and 10 in
Cases I/II/III); each obstruction type is detected in 10/10. Case IV's false alarm
causes neither maintenance deployment nor actuation but fails its
criterion. Under binomial independence, 95\% Wilson intervals are
59.6--98.2\% for Cases I/IV and 49.0--94.3\% for II/III; they exclude
repeated-setup dependence.

Twenty obstruction requests yield 19 verified candidates, 18 commits,
and 16 completions (80.0\% of requests; 88.9\% of commits).
Cases II/III contribute 9/10 and 10/10 verified candidates, respectively,
9/10 commits each, and eight completions each.

\begin{table}[!t]
\centering
\footnotesize
\renewcommand{\arraystretch}{1.08}
\setlength{\tabcolsep}{3pt}
\begin{adjustbox}{max width=\linewidth}
\begin{tabular*}{\columnwidth}{@{\extracolsep{\fill}}lrrrrr@{}}
\toprule
Case & Outcome & Mission & Detect & Replan &
\shortstack{Fault-to-\\terminal} \\
\midrule
I & 9/10 & 180 & -- & -- & -- \\
II & 8/10 & 340 & 0.8 & 110 & 215 \\
III & 8/10 & 290 & 0.6 & 75 & 270 \\
IV & 9/10 & 85 & -- & -- & -- \\
\bottomrule
\end{tabular*}
\end{adjustbox}
\caption{Hardware outcomes and phase means (s). Mission: approach to
decision; detection/replanning: obstructions. Outcome and timing
populations differ.}
\label{tab:hardware-results}
\label{tab:hardware-timing}
\end{table}

Figure~\ref{fig:hardware-planning-metrics} reports phase means. Nominal
planning includes thermal interpretation and a policy, including no
intervention; admission does not imply correct recognition. Costs use ten
requests/condition/phase; structure uses ten nominal artifacts and nine/ten
verified continuations in II/III. Successive forests are not summed.

\subsection{Commit Protection, Retry Progress, and Overhead}
\label{subsec:planning-budget}
\label{subsec:timing-results}
\label{subsec:execution-results}
\label{subsec:revision-results}

Table~\ref{tab:commit-tests} separates protection from progress.
Mismatches follow verification; substitution precedes immutable executor
construction. A forced check/install race contrasts non-atomic checking
with gated serialization. Valid controls require first-attempt dispatch;
transient/persistent changes distinguish recovery from terminal halt.

\begin{table}[!t]
\centering\footnotesize
\setlength{\tabcolsep}{3pt}
\renewcommand{\arraystretch}{1.06}
\begin{adjustbox}{max width=\linewidth}
\begin{tabular*}{\columnwidth}{@{\extracolsep{\fill}}llrrr@{}}
\toprule
Condition & Event & U & N & F \\
\midrule
Unchanged valid & Commit & 20 & 20 & 20 \\
Mission changed & Bad & 20 & 0 & 0 \\
Revision changed & Bad & 20 & 0 & 0 \\
State changed & Bad & 20 & 0 & 0 \\
Artifact substituted & Bad & 20 & 0 & 0 \\
Check/install race & Bad & 20 & 20 & 0 \\
Old queued entries & Dispatch & 0 & 0 & 0 \\
Refresh episode & Recovery & -- & -- & 16 \\
Persistent changes & Halt & -- & -- & 4 \\
\midrule
\multicolumn{2}{l}{Gate overhead median/p95 (ms)} & -- & 1/2 & 2/5 \\
\bottomrule
\end{tabular*}
\end{adjustbox}
\caption{Commit tests: 20 cases/test; refresh rows partition 20 episodes.
Entries count events; Bad: invalid-context dispatch.
U/N/F: Sec.~\ref{subsec:ablations}. Overhead excludes generation/validation.}
\label{tab:commit-tests}
\end{table}

Traces link snapshot $(r,h_s)$, artifact $h_P$, intervening delta,
rejection, remaining calls, refreshed context, and terminal commit/halt;
attempt IDs distinguish rejection from recovery.

FAIL means are 0.58\,s detection, 125.5\,s verified replanning, and
91.0 simulator seconds post-fault execution; the 125.2\,s all-request
cost uses different weighting. Table~\ref{tab:hardware-timing} gives
hardware latencies; local thermal assessment adds 2.0\,s separately
from model interpretation.

\section{Limitations and Conclusion}
\label{sec:conclusion}
\label{subsec:discussion}

\method{} combines complete model-authored forests, deterministic
checking, and atomic state-bound replacement. Matched comparisons
separate contract errors, context protection, useful recovery, and
planning latency.

Admission assumes correct contracts/state; a bounded rollout cannot
establish perception correctness, collision avoidance, physical safety,
or all-schedule validity. Checks can reject executable forests;
regeneration is costly. Four hardware conditions limit generalization.
Compactness or rejection alone does not establish an advantage.

\bibliographystyle{ieeetr}
\bibliography{references}

\end{document}